\documentclass[letterpaper]{article}
\usepackage[preprint]{aaai2027}
\usepackage{graphicx}
\usepackage{float}
\usepackage{booktabs}
\usepackage{amsmath}
\usepackage{natbib}
\usepackage[hyphens]{url}
\setkeys{Gin}{height=0.32\textheight,keepaspectratio}
\title{CreSTAL: An In Silico Reinforcement Learning Environment for Targeted Materials Editing}

\author{
    Jordan Madison\textsuperscript{\rm 1}\thanks{Joint first authors with equal contributions.},
    Amandeep Gupta\textsuperscript{\rm 1}\footnotemark[1],
    Piyush Jha\textsuperscript{\rm 1}, and
    Vijay Ganesh\textsuperscript{\rm 1}
}
\affiliations{
    \textsuperscript{\rm 1}Georgia Institute of Technology, USA\\
    \{jmadison9, alnu46, piyush.jha, vganesh45\}@gatech.edu
}

\begin{document}
\maketitle
\raggedbottom
\begin{abstract}
We present CreSTAL, an in silico reinforcement learning environment for
training language models to edit crystalline materials toward desired
properties, together with an open dataset of $2.61$ million computed edit
evaluations. The environment connects structured proposals to composition
checks, learned-force relaxation, and property prediction, recording the
outcomes used to construct scalar rewards. We study supervised fine-tuning
followed by single-edit RL for four open language models, evaluating
successive editing on $1{,}000$ held-out materials with a $1.4\pm0.05$~eV
band-gap target. Qwen3-4B improves from $111$ to $148$ target hits, while
other models show smaller gains or declines. Two Qwen reward variants
reach $156$ and $157$ hits, compared with $143$ for CDVAE latent-space
optimization. The released resource contains raw and curated candidate
views, starting structures, historical demonstrations, and training-ready
conversations. Together, CreSTAL and its dataset provide infrastructure
for studying property-directed materials-editing policies and their rewards.
\end{abstract}

\section{Introduction}
Materials discovery requires deciding how a change to a composition or
structure will affect a desired property. A useful automated system must
connect proposed changes to executable tools, assess their outcomes, and
learn which choices to make next. Language models offer a flexible interface
for proposing edits and describing their motivation. Materials tools provide
the execution and property feedback needed to turn those proposals into a
learning problem.

LLMatDesign~\cite{jia2024llmatdesignautonomousmaterialsdiscovery} demonstrates
an iterative workflow in which pretrained language models propose crystal
edits, tools relax and score the resulting materials, and previous attempts
inform later decisions. CreSTAL\footnote{Code: \url{https://github.com/jordanmadison/CreSTAL}} builds on this interaction by exposing
outcomes as training signals. Supervised demonstrations first teach a model
to express an edit and its hypothesis. Reinforcement learning then rewards
new proposals using execution checks and predicted property changes.

Our design is inspired by reinforcement learning from symbolic feedback
(RLSF)~\cite{jha2024rlsf}. RLSF uses diagnostic information from tools to
train language models. CreSTAL combines programmatic checks and learned
materials predictions into a validation record, from which a scalar reward
is assigned to the whole proposal. This interface separates the policy,
execution tools, and scoring rule so that each can be studied explicitly.

We also release the candidate evaluations underlying demonstration
construction\footnote{Dataset: \url{https://huggingface.co/datasets/Amandee/CreSTAL-Material-Modifications}}. The full pool contains alternatives beyond the edits selected
for SFT, allowing users to define new targeting rules, choose demonstrations,
or construct preferences among edits of the same material. The release
preserves historical records while providing separately documented corrections,
numeric filters, and material-disjoint splits. These new release views do
not retroactively change the experiments reported here.

The study targets band gap, the energy separation between valence and
conduction bands, using the $1.4$~eV objective adopted by LLMatDesign.
Training rewards a single proposed edit without history; evaluation allows
up to seven successive attempts per material. This distinguishes learning
an individual editing decision from evaluating a policy in an iterative
workflow. Four model families and two additional reward settings illustrate
how the environment supports comparisons of both model behavior and scoring
choices.

Our contributions are:
\begin{itemize}
\item An RL environment for materials editing that links structured actions,
execution tools, predicted properties, and scalar training rewards through
explicit validation records.
\item A public resource of $2{,}614{,}404$ computed edit evaluations across
$7{,}676$ starting material IDs, accompanied by raw and curated views,
historical demonstrations, and reusable preparation scripts.
\item A four-model SFT/RL study with sequential held-out evaluation, paired
material-level analysis, generative baseline context, reward variants, and
a descriptive historical comparison of demonstration-selection strategies.
\end{itemize}

The primary contribution is the environment and reusable data resource.
The experiments show that RL in CreSTAL improves property targeting in
two of four widely used open model families, with further gains from
reward redesign on Qwen. These results demonstrate a practical route from
pretrained language models to learned materials-editing policies, while
revealing model-dependent responses to training.

\section{CreSTAL: Learning to Edit Materials}
\label{sec:core-environment}

\begin{figure}[t]
\centering
\includegraphics[width=\linewidth]{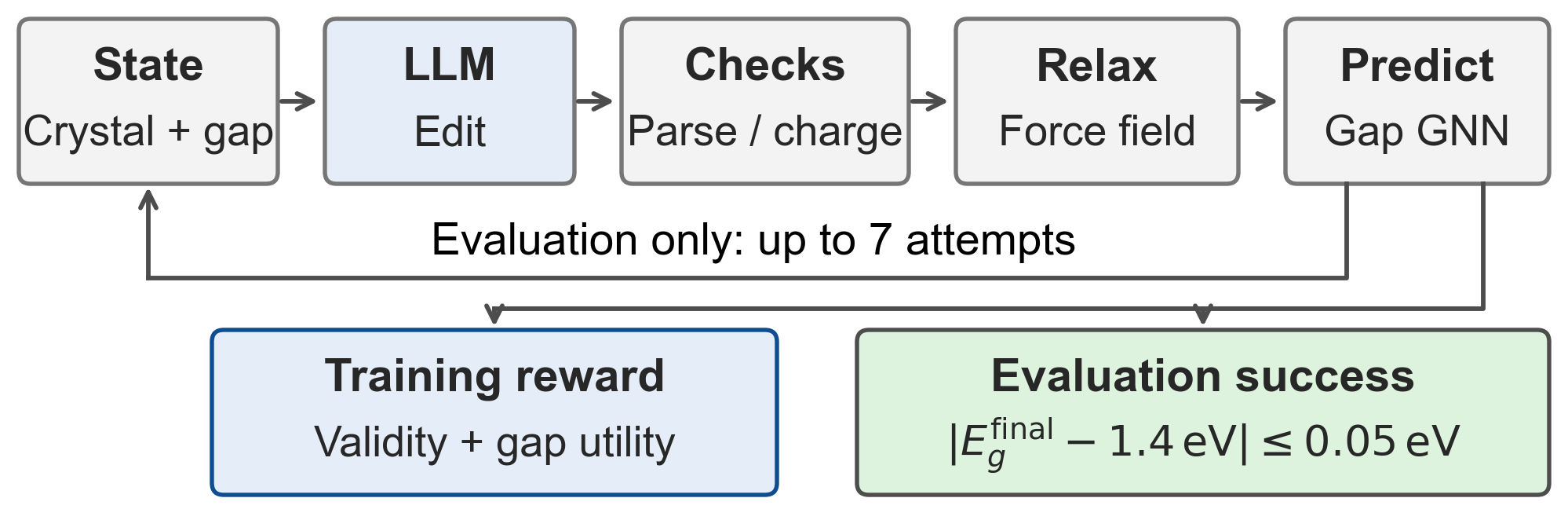}
\caption{CreSTAL's editing interaction. RL scores individual proposals
without attempt history. During evaluation, recent attempts are included
in the prompt and the process repeats for up to seven attempts.}
\label{fig:full-pipeline}
\end{figure}

CreSTAL exposes a crystal-editing interaction to a trainable language-model
policy. The environment maintains the crystal structure, executes edits,
and evaluates outcomes; the policy selects an edit from a textual description
of the current material. Figure~\ref{fig:full-pipeline} shows this separation.

\subsection{State, actions, and tool outcomes}
An evaluation episode begins with one starting crystal and a desired
property value. Its components are:
\begin{itemize}
\item \textbf{State.} The environment retains atomic coordinates and lattice
vectors. The model sees a formula, the current property value, the objective,
and a summary of recent attempts.
\item \textbf{Action.} The response contains a textual hypothesis and one
structured edit: add, remove, substitute, or exchange. Addition inserts one
atom at a random position in the cell. Removal and substitution act on all
sites of the selected element; exchange swaps the two selected elements.
\item \textbf{Transition.} The environment parses the response, applies the
edit, checks its composition, relaxes the structure with a learned force
model, and predicts the new property with MatDeepLearn~\cite{fung2021matdeeplearn}.
\item \textbf{Feedback.} A validation record stores checks, execution
failures, relaxation results, predicted values, and reward components.
The reward function turns these outcomes into a scalar training signal.
\end{itemize}

Failed attempts leave the crystal unchanged. Evaluation prompts include
up to five recent attempts, while detailed failure reasons remain in the
record. An episode ends after an executed target hit or seven attempts.
For this study, a target hit means that the final recorded band gap satisfies
$|E_g-1.4|\leq0.05$~eV. This criterion does not add a geometry filter; an
unchanged material can also finish in band. Appendix~\ref{sec:full-methods}
gives the prompts, checks, and execution settings.

\subsection{Reward construction}
Let $d_s$ and $d_f$ be the initial and post-edit absolute distances from
$1.4$~eV, measured in eV. For an edit receiving an outcome score, the original
reward combines check bonuses with property utility:
\begin{equation}
R=0.2I_p+0.3I_e+0.5I_d+u,
\end{equation}
where $I_p$, $I_e$, and $I_d$ indicate successful parsing, execution, and
acceptance by the composition checks. The property term is
\begin{equation}
u=\tanh\!\left(\frac{\max(0,d_s-d_f)}{0.5}\right)
\exp\!\left(-\frac{d_f^2}{2(0.5)^2}\right).
\end{equation}
The first factor rewards progress and the second favors endpoints near
the target. Positive utility requires a reduction in target error. Parse,
modification/chemistry, and runtime failures receive $-0.5$, $-1$, and $-2$,
respectively. Appendix~\ref{sec:validation-record} describes the branches
that determine the recorded score.

We evaluate two additional reward settings on Qwen. Define normalized
progress as $p=\operatorname{clip}((d_s-d_f)/\max(d_s,0.1),-1,1)$, the fraction
of initial error removed, bounded to $[-1,1]$. Progress--Success replaces
$u$ with $p+2I[d_f\leq0.05]$, directly rewarding entry into the target band.
Tiered Target uses $0.2p$ plus the highest applicable bonus: $3$, $1$, or
$0.5$ within $0.05$, $0.10$, or $0.20$~eV, respectively. It also reduces the
check bonuses to $0.04$, $0.06$, and $0.10$. Thus, it changes both target
emphasis and the relative contribution of execution checks.

\begin{figure}[t]
\centering
\includegraphics[width=0.9\linewidth]{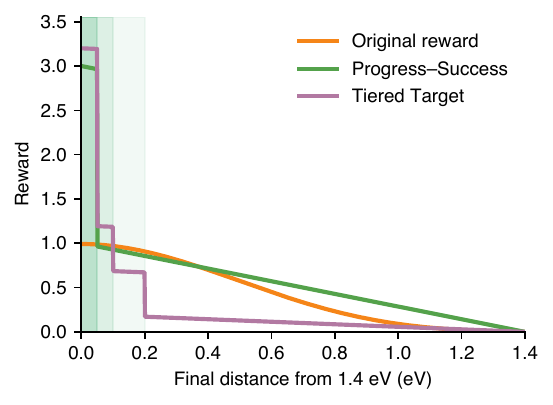}
\caption{Property-reward terms at a starting target distance of $1.4$~eV,
excluding check bonuses. The original term changes smoothly; the two
variants explicitly reward reaching specified distance bands.}
\label{fig:core-rewards}
\end{figure}

\section{Demonstrations and the Open Dataset}
\label{sec:core-data}

The data resource extends the environment's usefulness beyond the particular
models evaluated here. Instead of releasing only the edits selected for
training, we retain the evaluated alternatives from which demonstrations
can be chosen. This supports new selection rules and preferences between
edits of the same material.

\subsection{Constructing demonstrations}
The source pool contains $8{,}000$ materials. Its generated candidate archive
contains $2{,}614{,}404$ records covering $7{,}676$ material IDs, with an edit,
resulting formula, and property value for each candidate. Greedy selection
chooses the plausible edit closest to the band-gap target across operations.
Because an operation can repeatedly supply the best candidate, this can
produce an unequal operation mix.

Operation-balanced selection first assigns each unique starting formula
one of the four operations with equal probability, using seed $42$.
It then restricts candidates to plausible edits of that operation and
chooses the candidate closest to $1.4$~eV. This balances assignments in
expectation, rather than imposing exact final operation counts.

DeepSeek-R1-Distill-Llama-70B supplies the accompanying text in two passes.
The first receives the starting state, chosen edit, resulting formula, and
objective, and proposes a mechanistic hypothesis without receiving the
numeric post-edit property. The second rewrites that hypothesis with
instructions to omit numerical property values. The rewritten rationale
and the chosen edit form the demonstrated assistant response. The historical
SFT artifact contains $13{,}085$ examples from $7{,}394$ parents, combining
$6{,}377$ band-gap and $6{,}708$ formation-energy examples.
Appendix~\ref{sec:synthetic-sft} gives the complete information flow.

\subsection{Release views and reuse}
CreSTAL Material Modifications~\cite{crestaldata2026} provides starting
structures, raw candidate records, an annotated view with corrections and
quality flags, a curated edit view, historical SFT records, and newly
formatted conversations (Table~\ref{tab:core-release}). The configurations
are overlapping views of the resource, not independent datasets to sum.

\begin{table}[t]
\centering\small
\begin{tabular}{@{}lr@{}}
\toprule
Release component & Records \\
\midrule
Starting materials & 7,676 \\
Raw / annotated edits, each & 2,614,404 \\
Curated edits & 2,289,095 \\
Historical SFT records & 13,085 \\
Release SFT conversations & 12,763 \\
\bottomrule
\end{tabular}
\caption{Version 1.0.0 of the public dataset. Curated release views are
separate from the historical artifacts used in the reported experiments.}
\label{tab:core-release}
\end{table}

Release preparation exposes canonical material IDs, recovers task-appropriate
starting values, flags negative predicted gaps, and removes exact repeated
records from the curated view. It preserves the original values and
historical examples for traceability. Post-edit labels remain learned-model
predictions; the numeric filters do not establish physical validity.
Starting structures are included, but edited atomic coordinates are not.

All release views share a deterministic material-ID split so that one
parent's edits and conversations remain together. These splits differ from
the historical row-wise SFT split and policy evaluation. Users can train
edit-selection policies, choose different property targets, or construct
preferences by comparing candidate outcomes. Appendix~\ref{sec:dataset-release}
documents the corrections, split rule, licensing, and version-pinned access.

\section{Experimental Setup}
We use CreSTAL to study whether training on individual edits improves
targeting when a policy subsequently makes successive attempts. The four
starting checkpoints are Qwen3-4B-Instruct-2507, Minitron-4B-Base,
Llama-3.2-3B, and Phi-4-mini-reasoning. SFT uses synthetic demonstrations
with validation-loss checkpoint selection. Each selected model then receives
$1{,}000$ RL steps using Group Relative Policy Optimization
(GRPO)~\cite{shao2024deepseekmath} with the Dr.~GRPO loss~\cite{liu2025understanding}
and low-rank adaptation~\cite{hu2022lora}.

SFT and RL use individual edits without attempt history. Evaluation allows
up to seven successive attempts, updating the prompt after each one. The
SFT-source, RL-source, and policy-evaluation sets are disjoint by material ID.
All primary model comparisons use the same $1{,}000$ evaluation materials,
with $250$ each from starting-gap groups $0$, $(0,1]$, $(1,3]$, and $>3$~eV.
This equal-stratum sample defines the primary reported hit rates.
Only one training seed was used per reported setting. Detailed hyperparameters
and evaluation prompts are in Appendix~\ref{sec:full-methods}.

\paragraph{Generative baselines.}
CDVAE~\cite{xie2021cdvae} initializes one latent optimization from each of
the same $1{,}000$ starting crystals, targeting $1.4$~eV. Ten saved latent
states along the optimization are decoded, relaxed, and scored. A material
counts as a hit if any candidate's predicted gap is in band. Thus, CDVAE
uses ten decoded candidates per start, compared with up to seven sequential
LLM edit attempts. Separately, the DiffCSP~\cite{jiao2023diffcsp} experiment
screens $15{,}000$ generated candidates without a mapping to those starting
crystals. Both use the same post-relaxation gap criterion without an
additional geometry filter. Appendix~\ref{sec:generative-baselines} details
the generation and aggregation setup.

\section{Results}
\subsection{Training improves targeting unevenly across models}
Before SFT, all four checkpoints executed no edits and retained the same
$12$ materials whose recorded starting gap was already in band. SFT raises
target-hit rates to $11.1$--$12.1\%$. RL increases Qwen's hits to $148$ and
Minitron's to $135$, while Llama and Phi decline (Table~\ref{tab:core-models}).

\begin{table}[t]
\centering\small
\begin{tabular}{@{}lrr@{}}
\toprule
Model & Hits / 1,000 & Execution \% \\
 & SFT$\to$RL & SFT$\to$RL \\
\midrule
Qwen3-4B & 111$\to$\textbf{148} & 64.1$\to$55.3 \\
Minitron-4B & 121$\to$135 & 65.8$\to$59.9 \\
Llama-3.2-3B & 121$\to$119 & 61.2$\to$48.9 \\
Phi-4-mini & 118$\to$104 & 59.8$\to$74.7 \\
\midrule
CDVAE & 143 & --- \\
\bottomrule
\end{tabular}
\caption{Primary targeting results. LLM hits use final recorded gaps after
up to seven attempts; CDVAE counts any hit among ten decoded snapshots per
starting material. Execution rates use attempted LLM edits as denominator.}
\label{tab:core-models}
\end{table}

Execution and targeting measure different outcomes. Phi executes a larger
fraction of proposals after RL but reaches fewer targets. Qwen shows the
opposite combination: fewer executed proposals as a fraction of attempts,
but more target hits. Execution compliance alone therefore does not describe
whether a policy achieves the desired property.

For Qwen, RL gains hits on $128$ materials and loses hits on $91$ relative
to SFT, a net increase of $3.7$ percentage points. The exact paired McNemar
test gives $p=0.0148$; Holm correction across the four model comparisons
gives $p=0.059$. The observed gain does not pass the $0.05$ threshold after
that correction. These tests concern material-level outcomes for the evaluated
checkpoints, rather than training-run variability. Appendix~\ref{sec:supp-results}
provides the paired analysis and execution denominators.

CDVAE reaches $143/1{,}000$ starting materials ($14.3\%$), providing context
for targeting by latent optimization. DiffCSP yields $170$ in-band candidates
out of $15{,}000$ ($1.13\%$). The latter is a per-candidate generation yield,
whereas the LLM and CDVAE numbers count successful starting materials.

\subsection{Reward design changes Qwen's targeting outcomes}
Progress--Success and Tiered Target reach $156$ and $157$ hits, respectively,
compared with $148$ under the original reward (Table~\ref{tab:core-rewards}).
The explicit target-band bonuses in Figure~\ref{fig:core-rewards} change
what is rewarded near the goal. The evaluations show the resulting policies'
targeting performance; they do not isolate which component of a combined
reward setting produces the difference.

\begin{table}[t]
\centering\small
\begin{tabular}{@{}lrr@{}}
\toprule
Qwen3-4B setting & Hits / 1,000 & Hit rate \\
\midrule
Pre-SFT & 12 & 1.2\% \\
SFT & 111 & 11.1\% \\
RL: original & 148 & 14.8\% \\
RL: Progress--Success & 156 & 15.6\% \\
RL: Tiered Target & 157 & 15.7\% \\
\bottomrule
\end{tabular}
\caption{Qwen targeting across training stages and reward settings, using
the same primary evaluation materials and attempt budget.}
\label{tab:core-rewards}
\end{table}

In a separate analysis of $16{,}000$ fixed training outcomes, the correlation
between the original logged reward and target hits is $r=0.215$. Rescoring
those same outcomes with normalized progress plus a hit bonus gives
$r=0.596$. Holding outcomes fixed measures alignment between a score and
the hit indicator, rather than the effect of training a new policy. The
trained-policy comparisons and offline rescoring therefore answer distinct
questions. Additional distance summaries and scoring details are in
Appendix~\ref{sec:supp-results}.

\paragraph{Further analyses.}
The appendices examine which starting-gap groups reach the target, when
hits occur, final-gap distributions, and changes in edit choices during
training and evaluation. Earlier greedy and operation-balanced SFT runs
show a broader operation mix under balanced selection, but use different
material totals and checkpoint-selection rules. We present those results
as descriptive evidence in Appendix~\ref{sec:historical-sft}, separately
from the primary matched evaluation.

\section{Related Work and Scope of the Contribution}

\paragraph{Executable materials interactions.}
LLMatDesign uses language-model agents to interpret instructions, modify materials, and evaluate the resulting candidates with tools, including self-reflection over previous decisions \cite{jia2024llmatdesignautonomousmaterialsdiscovery}. It applies pretrained models to materials-design tasks without task-specific training. CreSTAL makes this style of materials editing trainable through supervised demonstrations and reinforcement learning from executable outcomes. It turns demonstrated edits into training examples and uses tool checks and predicted outcomes to reward new proposals. The trained models are then evaluated over successive editing attempts.

\paragraph{RLSF and structured validation records.}
RLSF obtains diagnostic certificates from symbolic tools and maps them to feedback to particular tokens or parts of a response~\cite{jha2024rlsf}. These certificates include practical diagnostics such as compiler errors and chemical-parser feedback. Certificate-driven evolutionary search applies a related idea to agentic scientific program optimization: failed candidates yield certificates of checker evidence, and the restrictions they justify are enforced during subsequent search~\cite{jha2026cdes}. CreSTAL uses RLSF-inspired tool-generated feedback for crystal editing through the validation record defined in Section~\ref{sec:validation-record}, combining programmatic checks with learned relaxation and property estimates.

In the reported experiments, the checks and outcomes determine one scalar reward per completion for GRPO~\cite{shao2024deepseekmath}. Section~\ref{sec:validation-record} explains how the validation record supports this score. Assigning feedback to individual parts of a response remains an open experiment.

\paragraph{Reward-driven language-model policies.}
BertRLFuzzer learns input mutations for web-application testing with a BERT-based RL agent~\cite{jha2023bertrlfuzzer}. LLMStinger fine-tunes an attacker language model by RL to generate adversarial suffixes~\cite{jha2024llmstinger}. OppropBERL combines graph representations and BERT-style reinforcement learning for type inference~\cite{jha2024oppropberl}. These applications motivate learning structured decisions from task outcomes. CreSTAL studies this interaction in materials editing, where execution tools and property predictors evaluate the proposed changes.

\paragraph{Specialized crystal generators.}
CDVAE combines a variational autoencoder with diffusion-based crystal generation and supports property optimization \cite{xie2021cdvae}. DiffCSP jointly models lattice parameters and fractional atomic coordinates with equivariant diffusion \cite{jiao2023diffcsp}. Our CDVAE comparison uses targeted generation from starting materials, whereas our DiffCSP comparison uses samples generated without a starting material. These are experimental configurations of the cited methods, not descriptions of their complete capabilities. Section~\ref{sec:generative-baselines} specifies the inputs, candidate budgets, and success units: CDVAE and LLM results count starting materials, while the DiffCSP result measures yield among generated candidates.

\paragraph{Research directions enabled by the environment.}
CreSTAL separates edit proposal, tool execution, and reward construction. This makes it possible to compare how detailed failure feedback, different property objectives, and training on complete editing episodes affect the learned policy. The current study establishes the single-edit training and sequential-evaluation setting from which these comparisons can be developed.

\section{Discussion and Limitations}
CreSTAL makes it possible to study the relationship between a policy's
proposals, tool outcomes, and rewards. Execution and targeting measure
different aspects of that interaction. Phi's execution rate rises after
RL while its target-hit count falls; Qwen's reward variants attain more
hits than its original-reward policy. These observations motivate evaluating
the desired property directly alongside execution diagnostics.

The check-bonus coefficients were selected empirically during reward
development. The available experiments do not establish optimal weights
or isolate the effect of each coefficient. Tiered Target changes both property bonuses and check weights;
its result characterizes that combined setting.

The $\pm0.05$~eV cutoff is an arbitrary, deliberately strict evaluation
choice. It is not a calibration of the predictor's error or a physical
acceptance standard. Hit counts depend on this threshold; the appendix
reports final-gap distributions and tolerance curves to show outcomes
beyond the single cutoff. Only one training seed was used for each reported
setting. Paired material-level tests and evaluation confidence intervals
do not measure variation across independent training runs.

The dataset's post-edit values are learned-model predictions. Its curated
view removes invalid numeric outcomes and duplicates but does not certify
physical feasibility. The historical SFT comparisons also use different
material totals and checkpoint-selection rules, and therefore characterize
recorded behavior rather than a matched causal effect of balancing.
Further physical validation and repeated training are needed to characterize
robustness. Appendix~\ref{sec:implementation-scope} describes the additional
implementation and validation scope.

\section{Conclusion and Availability}
CreSTAL makes property-directed materials editing a trainable capability
of open language models. RL improves targeting in Qwen and Minitron, and
reward redesign raises Qwen's target-hit count from 148 to 157, compared
with 111 after SFT. These gains show that both policy training and the
choice of feedback can improve the search for desired material properties.
The released dataset pairs millions of candidate edits with predicted
outcomes: researchers can use successful edits as demonstrations and compare
better and worse edits of the same material to train stronger policies.
The environment then enables further fine-tuning through new tool-evaluated
proposals. Together, these resources open a path toward language models
that learn increasingly effective materials-design strategies and guide
the discovery of promising candidates for physical validation.

Code is available at \url{https://github.com/jordanmadison/CreSTAL}.
The public dataset is available at
\url{https://huggingface.co/datasets/Amandee/CreSTAL-Material-Modifications},
version \texttt{v1.0.0}. An abbreviated account of this work was accepted to the AAAI-27 Student
Abstract and Poster Program.

\bibliography{references}

\begin{thebibliography}{13}
\providecommand{\natexlab}[1]{#1}

\bibitem[{Fung et~al.(2021)Fung, Zhang, Juarez, and
  Sumpter}]{fung2021matdeeplearn}
Fung, V.; Zhang, J.; Juarez, E.; and Sumpter, B.~G. 2021.
\newblock Benchmarking graph neural networks for materials chemistry.
\newblock \emph{npj Computational Materials}, 7(1): 84.

\bibitem[{Hu et~al.(2022)Hu, Shen, Wallis, Allen-Zhu, Li, Wang, Wang, and
  Chen}]{hu2022lora}
Hu, E.~J.; Shen, Y.; Wallis, P.; Allen-Zhu, Z.; Li, Y.; Wang, S.; Wang, L.; and
  Chen, W. 2022.
\newblock Lo{RA}: Low-Rank Adaptation of Large Language Models.
\newblock In \emph{International Conference on Learning Representations}.

\bibitem[{Jha, Arora, and Ganesh(2025)}]{jha2024llmstinger}
Jha, P.; Arora, A.; and Ganesh, V. 2025.
\newblock {LLM Stinger}: Jailbreaking {LLMs} Using {RL} Fine-Tuned {LLMs}
  (Student Abstract).
\newblock In \emph{Proceedings of the AAAI Conference on Artificial
  Intelligence}, volume~39, 29393--29395.

\bibitem[{Jha and Dietl(2024)}]{jha2024oppropberl}
Jha, P.; and Dietl, W. 2024.
\newblock {OppropBERL}: A {GNN} and {BERT}-Style Reinforcement Learning-Based
  Type Inference.
\newblock In \emph{2024 IEEE International Conference on Software Analysis,
  Evolution and Reengineering (SANER)}, 131--136.

\bibitem[{Jha, Ghosh, and Ganesh(2026)}]{jha2026cdes}
Jha, P.; Ghosh, A.; and Ganesh, V. 2026.
\newblock Towards Certificate-Driven Software Porting: A Self-Improving Agentic
  Harness for Scientific Program Optimization.
\newblock \emph{arXiv preprint arXiv:2609.34069}.

\bibitem[{Jha et~al.(2025)Jha, Jana, Suresh, Arora, and Ganesh}]{jha2024rlsf}
Jha, P.; Jana, P.; Suresh, P.; Arora, A.; and Ganesh, V. 2025.
\newblock {RLSF}: Fine-tuning {LLMs} via Symbolic Feedback.
\newblock In \emph{ECAI 2025}, volume 413 of \emph{Frontiers in Artificial
  Intelligence and Applications}, 1687--1694. IOS Press.

\bibitem[{Jha et~al.(2024)Jha, Scott, Ganeshna, Singh, and
  Ganesh}]{jha2023bertrlfuzzer}
Jha, P.; Scott, J.; Ganeshna, J.~S.; Singh, M.; and Ganesh, V. 2024.
\newblock {BertRLFuzzer}: A {BERT} and Reinforcement Learning Based Fuzzer
  (Student Abstract).
\newblock In \emph{Proceedings of the AAAI Conference on Artificial
  Intelligence}, volume~38, 23521--23522.

\bibitem[{Jia, Zhang, and
  Fung(2024)}]{jia2024llmatdesignautonomousmaterialsdiscovery}
Jia, S.; Zhang, C.; and Fung, V. 2024.
\newblock {LLMatDesign}: Autonomous Materials Discovery with Large Language
  Models.
\newblock \emph{arXiv preprint arXiv:2406.13163}.

\bibitem[{Jiao et~al.(2023)Jiao, Huang, Lin, Han, Chen, Lu, and
  Liu}]{jiao2023diffcsp}
Jiao, R.; Huang, W.; Lin, P.; Han, J.; Chen, P.; Lu, Y.; and Liu, Y. 2023.
\newblock Crystal Structure Prediction by Joint Equivariant Diffusion.
\newblock \emph{arXiv preprint arXiv:2309.04475}.

\bibitem[{Liu et~al.(2025)Liu, Chen, Li, Qi, Pang, Du, Lee, and
  Lin}]{liu2025understanding}
Liu, Z.; Chen, C.; Li, W.; Qi, P.; Pang, T.; Du, C.; Lee, W.~S.; and Lin, M.
  2025.
\newblock Understanding R1-Zero-Like Training: A Critical Perspective.
\newblock \emph{arXiv preprint arXiv:2503.20783}.

\bibitem[{Madison et~al.(2026)Madison, Gupta, Jha, and
  Ganesh}]{crestaldata2026}
Madison, J.; Gupta, A.; Jha, P.; and Ganesh, V. 2026.
\newblock {CreSTAL Material Modifications}.
\newblock Hugging Face dataset, version 1.0.0.

\bibitem[{Shao et~al.(2024)Shao, Wang, Zhu, Xu, Song, Bi, Zhang, Zhang, Li, Wu
  et~al.}]{shao2024deepseekmath}
Shao, Z.; Wang, P.; Zhu, Q.; Xu, R.; Song, J.; Bi, X.; Zhang, H.; Zhang, M.;
  Li, Y.; Wu, Y.; et~al. 2024.
\newblock {DeepSeekMath}: Pushing the limits of mathematical reasoning in open
  language models.
\newblock \emph{arXiv preprint arXiv:2402.03300}.

\bibitem[{Xie et~al.(2021)Xie, Fu, Ganea, Barzilay, and
  Jaakkola}]{xie2021cdvae}
Xie, T.; Fu, X.; Ganea, O.-E.; Barzilay, R.; and Jaakkola, T. 2021.
\newblock Crystal Diffusion Variational Autoencoder for Periodic Material
  Generation.
\newblock \emph{arXiv preprint arXiv:2110.06197}.

\end{thebibliography}
\appendix
\setcounter{secnumdepth}{2}
\renewcommand{\thefigure}{A\arabic{figure}}
\renewcommand{\thetable}{A\arabic{table}}
\renewcommand{\theequation}{A\arabic{equation}}
\setcounter{figure}{0}
\setcounter{table}{0}
\setcounter{equation}{0}
\setkeys{Gin}{height=0.32\textheight,keepaspectratio}
\section*{Appendix: Supporting Methods and Results}
The main text presents the environment, data resource, and primary policy
comparisons. This appendix supplies the exact interface and training
settings, data-construction and release details, additional experiments,
and diagnostics needed to interpret or reproduce those comparisons.
The historical SFT study is kept separate because its cohorts and checkpoint
selection differ from the main evaluation.


\section{Methods and Reproducibility}
\label{sec:full-methods}
\label{sec:supp-methods}

\subsection{The editing task and model inputs}

CreSTAL trains a language model to propose edits and uses tools to apply and
assess them. The model sees the crystal's formula, current property value,
and objective; the environment retains its atomic coordinates and lattice
vectors. During evaluation, the prompt also includes recent attempts.

This study targets band gap, the energy separation between valence and
conduction bands. A target hit means a final recorded gap within
$1.4\pm0.05$~eV. The target follows LLMatDesign's photovoltaic-motivated
example~\cite{jia2024llmatdesignautonomousmaterialsdiscovery}.
The implementation also supports reducing formation energy,
but that task is not evaluated here. Starting band gaps come from the dataset;
after an executed edit, the predictor supplies the updated value. If no edit
executes, the final recorded gap remains the starting dataset value. First-edit
progress therefore compares a dataset value with a post-edit prediction.

The model proposes one of four edits (Table~\ref{tab:edit-operators}) and
explains its choice in text called a hypothesis. The environment extracts
the edit from the response, applies it, and checks the composition. It then
relaxes the crystal---adjusting its geometry with a learned force model---and
predicts the band gap with MatDeepLearn~\cite{fung2021matdeeplearn}.

RL training rewards one proposed edit to a starting material. Evaluation
allows up to seven successive attempts per material, updating the prompt
after each attempt. An executed edit within the target band ends the episode;
failed attempts leave the material unchanged. Target hits count materials
whose final recorded gap is within the band.

\begin{table}[!htbp]
\centering\small
\begin{tabular}{@{}lp{0.70\columnwidth}@{}}
\toprule
Operator & Change before relaxation \\
\midrule
\texttt{add} & Insert one atom of the selected element at a random position within the cell. \\
\texttt{remove} & Delete all atoms of the selected element. \\
\texttt{substitute} & Replace all atoms of the selected element with atoms of the proposed element. \\
\texttt{exchange} & Swap the two selected elements throughout the structure. \\
\bottomrule
\end{tabular}
\caption{How each edit changes the crystal in LLMatDesign. A single proposal can affect multiple atoms.}
\label{tab:edit-operators}
\end{table}

\paragraph{Composition checks.}
If the response cannot be parsed into an edit, the edit cannot be applied,
or a chemistry check fails, the proposal stops before property prediction.
The charge check tries to assign oxidation states whose charges balance.
It accepts single-element compositions directly and permits metallic
compositions when assignment fails. The configured relaxed mode also permits
other failed assignments, so passing this check does not establish charge
neutrality. A second check limits the change in composition, as defined in
Section~\ref{sec:validation-record}.

\paragraph{Structural checks.}
Structural checks can reduce the reward without stopping the proposal.
A steric clash---atoms placed too close together---or volume expansion above
$20\%$ removes the composition-check bonus and any positive band-gap reward.
The separate stability check is disabled in these experiments.
These configured reward checks are distinct from the target-hit criterion,
which applies the gap threshold without an additional geometry filter.
Section~\ref{sec:implementation-scope} explains how to interpret the
recorded structural diagnostics.

\paragraph{What the model sees.}
The prompt contains a summary of up to five recent attempts: each proposed
edit, its hypothesis, the resulting property value, and available changes
from previous values. Detailed failure reasons remain in the logs and are
not included in this summary (Table~\ref{tab:observations}). The model is not
asked to generate a separate reflection after each attempt. SFT and
single-edit RL inputs contain no previous attempts.

\begin{table}[!htbp]
\centering\small
\begin{tabular}{@{}p{0.43\columnwidth}p{0.47\columnwidth}@{}}
\toprule
Information & Visibility \\
\midrule
Formula, current value, objective & Included in the model prompt. \\
Coordinates and lattice vectors & Retained by the environment only. \\
Previous attempts & Stored; the evaluation prompt includes a recent summary. \\
Detailed failure reasons & Logged; absent from the configured summary. \\
\bottomrule
\end{tabular}
\caption{Information shown to the model and retained by the environment.}
\label{tab:observations}
\end{table}

Table~\ref{tab:example-prompt} shows a representative first-step prompt,
including the system instructions, material state, target, available edits,
and required response format. SFT uses the same task and output structure,
paired with a demonstrated response. RL prompts have no previous attempts.
At evaluation, subsequent prompts replace the formula and property value
with the current state and append the recent-attempt summary inside
\texttt{<previous\_attempts>} tags. Property values are displayed to three
decimal places. The implementation also permits sending the accumulated
conversation or omitting history; no controlled comparison of these modes
is reported here.

\begin{table*}[t]
\small
\hrule\medskip
\begin{minipage}[t]{0.47\textwidth}
\raggedright
\textbf{System message}\par\smallskip
You are an expert material science assistant. Your goal is to design new
materials with certain target properties by modifying their existing
structure. Your response must always follow this XML output format:\par
\smallskip
\texttt{<hypothesis>} Your hypothesis for the modification
\texttt{</hypothesis>}\par
\texttt{<modification>} Your modification in the following format:
\texttt{[\$TYPE, \$ELEMENT\_1, \$ELEMENT\_2]}
\texttt{</modification>}.\par\smallskip
Requirements:\par
1. \texttt{\$HYPOTHESIS} should be your analysis and reason for choosing a modification.\par
2. \texttt{\$TYPE} should be the modification type; one of ``exchange'', ``substitute'', ``remove'', ``add''.\par
3. \texttt{\$ELEMENT} should be the selected element type to be modified.
For ``exchange'' and ``substitute'', two \texttt{\$ELEMENT} placeholders
are needed. For ``remove'' and ``add'', one \texttt{\$ELEMENT} placeholder is needed.
\end{minipage}\hfill
\begin{minipage}[t]{0.47\textwidth}
\raggedright
\textbf{User message}\par\smallskip
I have a material and it's band gap, the minimum energy required to excite
an electron that is stuck in its bound state into a free state where it can
participate in conduction.\par
\smallskip
\texttt{(DyB12, 0.000)}\par\smallskip
Please propose a modification to the material that results in a band gap
of 1.400 eV. You can choose one of the four following modifications:\par
\smallskip
1. exchange: exchange two elements in the material\par
2. substitute: substitute one element in the material with another\par
3. remove: remove an element from the material\par
4. add: add an element to the material\par
\smallskip
Take a deep breath and work on this problem step-by-step. Your thoughtful
and detailed analysis is highly appreciated.
\end{minipage}
\medskip\hrule
\caption{Representative first-step prompt reconstructed from the prompt template
using a logged starting state: DyB$_{12}$ (material ID \texttt{mp-1103476}),
with a starting band gap of $0.000$~eV and target $1.400$~eV.
Line breaks and punctuation are normalized for display; system-message
placeholders define the required output format.}
\label{tab:example-prompt}
\end{table*}

\subsection{Structured validation records and reward construction}
\label{sec:validation-record}

For each proposed edit, CreSTAL records which checks ran, their results,
and any predicted property change. This \emph{validation record} also stores
relaxation results and the reward components. The reward function uses the
checks and outcomes to assign one numerical score for training. During
evaluation, the next prompt receives a summary of previous attempts;
detailed failure reasons remain in the record.

For example, a parsing failure receives a reward of $-0.5$ and has no
post-edit property prediction. An unperformed or disabled check does not
count as evidence of validation. Target success is assessed separately by
checking whether the final recorded gap is within the target band.

RLSF uses tool-generated diagnostic certificates to assign feedback to
parts of a response~\cite{jha2024rlsf}. CreSTAL's RLSF-inspired feedback uses
checks and outcomes to score the response as a whole. The reported experiments use scalar
rewards, not feedback assigned to individual tokens.

\paragraph{Failure penalties and outcome bonuses.}
If parsing, modification, or chemistry fails before a property prediction is
available, the reward is the corresponding penalty in
Table~\ref{tab:reward-components}. For an executed edit without a
steric clash or fatal volume expansion, the outcome reward is
\begin{equation}
 r=b_p\mathbf{1}[\mathrm{parse}]+b_e\mathbf{1}[\mathrm{execute}]
   +b_d\mathbf{1}[\mathrm{domain}]+u.
 \label{eq:supp-reward}
\end{equation}
The composition-check bonus, labeled ``domain'' in the equation, requires
passing both the charge check and a limit on composition change. To measure
that change, the environment represents each composition by numerical
summaries of its elements (Magpie features). It compares the before/after
feature vectors using their variation and correlations in the training data
(Mahalanobis distance), with a threshold of $26$.

\begin{table}[!htbp]
\centering\small
\begin{tabular}{@{}lr@{}}
\toprule
Condition or component & Value \\
\midrule
Parsing failure (early stop) & $-0.5$ \\
Modification failure (early stop) & $-1.0$ \\
Chemistry failure (early stop) & $-1.0$ \\
Runtime failure & $-2.0$ \\
Parsing bonus, $b_p$ & $0.2$ \\
Execution bonus, $b_e$ & $0.3$ \\
Composition-check bonus, $b_d$ & $0.5$ \\
\bottomrule
\end{tabular}
\caption{Original reward coefficients. Early-stop penalties replace the outcome reward; bonuses contribute to Eq.~\eqref{eq:supp-reward}.}
\label{tab:reward-components}
\end{table}

\paragraph{Band-gap reward term.}
Let $d_s$ and $d_f$ be the absolute distances of the starting and post-edit
band gaps from $1.4$~eV. With distances in eV,
\begin{equation}
 u=\tanh\!\left(\frac{\max(0,d_s-d_f)}{0.5}\right)
   \exp\!\left(-\frac{d_f^2}{2(0.5)^2}\right).
 \label{eq:supp-utility}
\end{equation}
The first factor rewards movement toward the target; the second favors
final values closer to it. The term is positive only for progress. For a
fixed starting distance, closer final values receive more reward.

\paragraph{Reward after relaxation.}
An edit can still receive reward if relaxation reaches its iteration limit
before converging. We score the returned structure using the same composition
checks, structural checks, and predicted band gap.

\paragraph{Reward follow-ups.}
\label{sec:reward-followups}
The two Qwen follow-ups add explicit bonuses for ending within specified
distances of the target. With distances in eV, normalized progress is
\begin{equation}
 p=\operatorname{clip}\!\left(\frac{d_s-d_f}{\max(d_s,0.1)},-1,1\right).
\end{equation}
This measures the fraction of the starting error removed, limits the result
to $[-1,1]$, and uses a $0.1$~eV floor to avoid division by very small errors.
Progress--Success replaces $u$ with
\begin{equation}
 u_{\mathrm{PS}}=p+2\mathbf{1}[d_f\leq0.05].
\end{equation}
Tiered Target replaces it with
\begin{equation}
 u_{\mathrm{TT}}=0.2p+
 \begin{cases}
 3, & d_f\leq0.05,\\
 1, & 0.05<d_f\leq0.10,\\
 0.5, & 0.10<d_f\leq0.20,\\
 0, & d_f>0.20.
 \end{cases}
\end{equation}
Only one distance-band bonus applies. Progress--Success retains the original
check bonuses. Tiered Target reduces the parsing, execution, and
composition-check bonuses to $0.04$, $0.06$, and $0.10$. Thus, it changes
more than the band-gap reward term. Both follow-ups are exploratory experiments designed after examining
the original reward.
Tiered Target has checkpoint evaluation results, but its training-attempt
logs are absent from the supplied archive.

\subsection{Data construction and model training}

\paragraph{Data for demonstrations and RL.}
SFT learns from examples of proposed edits and their reasoning; RL evaluates
new proposals on a separate set of starting materials. Table~\ref{tab:material-pools}
lists the stored material sets for SFT, RL, and evaluation. No material ID
appears in more than one of these sets.

The candidate-edit dataset contains $2{,}614{,}404$ records of proposed edits,
starting formulas and properties, and resulting formulas and properties.
The demonstration-generation procedure adds reasoning text to selected
edit records using DeepSeek-R1-Distill-Llama-70B. Section~\ref{sec:synthetic-sft}
describes candidate selection, operation balancing, and both teacher passes.

\begin{table}[!htbp]
\centering\small
\begin{tabular}{@{}lr@{}}
\toprule
Stored material set & Unique IDs \\
\midrule
SFT source materials & $8{,}000$ \\
RL source materials & $19{,}136$ \\
Held-out evaluation sample & $1{,}000$ \\
\bottomrule
\end{tabular}
\caption{Separate material sets for SFT, RL, and evaluation. These counts refer to materials, not demonstrated edits or training steps.}
\label{tab:material-pools}
\end{table}

The SFT dataset contains $13{,}085$ demonstrations: $6{,}377$ for band gap
and $6{,}708$ for formation energy, drawn from $7{,}394$ of the $8{,}000$
SFT source materials. Each supplies a material description,
a proposed edit, and generated reasoning for that edit. These
form single-response examples: a system instruction, a user request, and
one demonstrated model response. RL and evaluation in this study focus
on band-gap targeting.

SFT data preparation randomly splits these demonstrations by row
($80\%$/$10\%$/$10\%$, seed $42$), yielding $10{,}468$ training,
$1{,}308$ validation, and $1{,}309$ test examples.

The RL material set contains $770$ records without a usable structure.
Removing them leaves $18{,}366$ input examples, matching the count in
Qwen's training log. This is a dataset size, not a count of training steps.

\paragraph{From individual edits to successive attempts.}
RL begins with the SFT model and rewards individual proposals made from
starting-material states, without previous-edit history. Evaluation then
uses that model to make successive attempts on the updated material.
This tests whether learning from individual edits improves targeting over
an episode.

Training on full episodes would require sampling groups of complete editing
sequences and deciding how their rewards apply to individual responses.
It would also require repeated tool calls and handling longer histories.
The reported experiments use single-edit training; they do not compare it
with training on full episodes.

\paragraph{Training settings.}
The base models are Qwen3-4B-Instruct-2507, Llama-3.2-3B,
Phi-4-mini-reasoning, and Minitron-4B-Base. SFT model snapshots (checkpoints) are selected by
loss on validation demonstrations, independently of target hits. Multiple
examples are packed into each training sequence. Each selected model then
receives $1{,}000$ RL training steps using the Dr.~GRPO objective~\cite{shao2024deepseekmath,liu2025understanding}.
GRPO compares rewards for multiple responses to the same starting-material
prompt. Training uses low-rank adaptation (LoRA)~\cite{hu2022lora};
Table~\ref{tab:training-settings} gives its rank and alpha parameter along
with the other shared settings. Rank-stabilized LoRA is enabled, so alpha
is a configuration parameter rather than the effective adapter multiplier.

\begin{table}[!htbp]
\centering\small
\begin{tabular}{@{}lr@{}}
\toprule
RL setting & Value \\
\midrule
Training steps & $1{,}000$ \\
Checkpoint interval & $100$ steps \\
Learning rate & $5\times10^{-6}$ \\
KL coefficient, $\beta$ & $0.08$ \\
Completions per group & $32$ \\
Per-device training batch size & $1$ \\
Gradient accumulation steps & $4$ \\
LoRA rank / alpha & $32$ / $64$ \\
\bottomrule
\end{tabular}
\caption{Shared training settings for the reported RL runs.}
\label{tab:training-settings}
\end{table}

\begin{table}[!htbp]
\centering\small
\begin{tabular}{@{}lp{0.60\columnwidth}@{}}
\toprule
Models & Additional recorded settings \\
\midrule
Phi, Minitron & Token-level importance-sampling weights capped at $10$; Liger fused loss disabled. \\
Qwen, Llama & Shared TRL library defaults. \\
Minitron & Fused AdamW optimizer; bfloat16 arithmetic. \\
\bottomrule
\end{tabular}
\caption{Implementation settings. Minitron's optimizer setting was not independently established for all four runs.}
\label{tab:implementation-settings}
\end{table}

\paragraph{Evaluated checkpoints.}
Table~\ref{tab:evaluated-checkpoints} identifies the selected SFT checkpoints
and the final RL checkpoints. All four RL runs use the scalar reward in
Section~\ref{sec:validation-record} and the shared settings in
Table~\ref{tab:training-settings}. Intermediate evaluations are available
for Qwen at RL step $200$ on $944$ materials and Llama at step $300$ on
$500$ materials; the primary SFT and RL-1000 comparisons each use the full
$1{,}000$-material sample.

\begin{table}[!htbp]
\centering\small
\begin{tabular}{@{}lrr@{}}
\toprule
Model & SFT checkpoint & Final RL step \\
\midrule
Qwen3-4B & $174$ & $1{,}000$ \\
Llama-3.2-3B & $174$ & $1{,}000$ \\
Phi-4-mini & $172$ & $1{,}000$ \\
Minitron-4B & $174$ & $1{,}000$ \\
\bottomrule
\end{tabular}
\caption{Checkpoints used for the primary comparisons. SFT checkpoint numbers
identify weights selected by validation loss; RL checkpoints are evaluated
after $1{,}000$ training steps.}
\label{tab:evaluated-checkpoints}
\end{table}

\subsection{Evaluation and reproducibility protocol}

Each SFT and final RL checkpoint is evaluated on the same $1{,}000$ held-out
materials, with $250$ drawn from each starting-gap group
(Table~\ref{tab:evaluation-strata}). Each material receives one episode of
at most seven attempts. The primary result counts materials ending within
the target band. The balanced sample gives the four groups equal
representation. Where specified, diagnostic plots instead weight the groups
by their proportions in the held-out pool; those percentages need not equal
the primary hit count divided by $1{,}000$.

\begin{table}[!ht]
\centering\small
\begin{tabular}{@{}llrr@{}}
\toprule
Group & Starting gap (eV) & Pool & Sample \\
\midrule
Metal & $=0$ & $5{,}542$ & $250$ \\
Narrow & $(0,1]$ & $954$ & $250$ \\
Moderate & $(1,3]$ & $1{,}377$ & $250$ \\
Wide & $>3$ & $807$ & $250$ \\
\midrule
Total & & $8{,}680$ & $1{,}000$ \\
\bottomrule
\end{tabular}
\caption{Starting-gap groups and counts from the evaluation manifest (sampling seed $42$).}
\label{tab:evaluation-strata}
\end{table}

\begin{table}[!ht]
\centering\small
\begin{tabular}{@{}lr@{}}
\toprule
Generation setting & Value \\
\midrule
Temperature & $0.6$ \\
Top-$p$ & $0.9$ \\
Top-$k$ & $50$ \\
Repetition penalty & $1.15$ \\
Maximum new tokens & $1{,}024$ \\
\bottomrule
\end{tabular}
\caption{Generation settings recorded in the shared run configuration. These fields were not independently recorded in every evaluation worker's metadata.}
\label{tab:generation-settings}
\end{table}

\paragraph{Scope of the evidence.}
The reported outcomes measure property targeting with the environment's
predictors. Section~\ref{sec:implementation-scope} describes the physical
interpretation of these outcomes, the visibility of the crystal state,
and the scope of the material-ID holdout.

\section{Constructing the Synthetic SFT Data}
\label{sec:synthetic-sft}

SFT teaches the model to express a materials-editing decision as a hypothesis
and a structured modification. We build these demonstrations in two stages:
first select an edit using its evaluated property outcome, then generate
an explanation for that edit. The resulting training response contains the
explanation and modification, rather than a transcript of the search that
selected it.

\subsection{From candidate modifications to selected edits}

The candidate pool contains $2{,}614{,}404$ property-specific modification
records derived from $8{,}000$ source materials. A record stores the starting
material, starting property, proposed operation and elements, resulting
formula, and resulting property value. These are candidate records, not
distinct starting crystals or independent demonstrations.

For band-gap targeting, greedy selection retains the plausible candidate
whose resulting gap is closest to $1.4$~eV. This chooses an edit for its
targeting outcome, but can produce unequal numbers of examples for the four
operations: an operation that repeatedly gives the closest candidate also
appears more often in the demonstrations.

The operation-balanced procedure changes selection as follows:
\begin{enumerate}
\item Assign each unique starting formula one of add, remove, substitute,
or exchange, each with probability $1/4$, using seed $42$.
\item Restrict that formula's candidates to plausible edits of its assigned
operation.
\item Select the candidate with the resulting gap closest to $1.4$~eV.
\end{enumerate}
Assignment occurs before ranking by target distance. The procedure balances
the assigned operations in expectation; it does not require the retained
dataset to contain exactly $25\%$ of each operation. Section~\ref{sec:historical-sft}
reports earlier experiments using the two selection procedures.

\subsection{Generating the hypothesis and final response}

The teacher is DeepSeek-R1-Distill-Llama-70B. Its first prompt supplies the
starting formula and property, the selected modification, the resulting
formula, and the property objective. It requests a three-sentence hypothesis
describing structural or electronic mechanisms and relevant uncertainty.
Although the candidate record contains a post-edit property value, that
numeric value is not supplied in this first prompt. The teacher explains
an already selected edit; it does not choose the edit at this stage.

A second teacher prompt rewrites the hypothesis into a short mechanistic
rationale. It instructs the teacher to assume the property change is unknown
and to avoid stating or inferring numerical property values. The rewritten
rationale becomes the text inside \texttt{<hypothesis>}; the selected edit
becomes the content of \texttt{<modification>}. These two blocks form the
assistant response paired with the material-editing request. The requested
explanation is a synthetic training target, rather than an independently
verified account of the material's electronic behavior.

\begin{table}[!htbp]
\centering\small
\begin{tabular}{@{}lp{0.63\columnwidth}@{}}
\toprule
Stage & Information supplied or produced \\
\midrule
Candidate scoring & Starting material, edit, resulting formula and property. \\
Edit selection & Target-nearest plausible edit, optionally restricted to an assigned operation. \\
First teacher pass & Starting state, selected edit, resulting formula, and objective; no numeric post-edit property. \\
Second teacher pass & First hypothesis, rewritten with instructions to omit numerical property values. \\
SFT response & Rewritten rationale in the hypothesis block and selected edit in the modification block. \\
\bottomrule
\end{tabular}
\caption{Information flow in synthetic demonstration construction. Property
outcomes guide edit selection; the teacher supplies the accompanying text.}
\label{tab:synthetic-information}
\end{table}

Generation uses one hypothesis per selected record, temperature $0.6$,
top-$p=0.95$, and a $1{,}024$-token cap per teacher pass. The final
demonstration dataset has $13{,}085$ rows: $6{,}377$ for band gap and
$6{,}708$ for formation energy, representing $7{,}394$ distinct source
material IDs. The row-wise $80/10/10$ split produces $10{,}468$ training,
$1{,}308$ validation, and $1{,}309$ test demonstrations. These internal
demonstration splits serve SFT development; the separate material-ID
holdout is used to evaluate editing policies.

\section{The CreSTAL Material Modifications Dataset}
\label{sec:dataset-release}

Alongside the environment, we release CreSTAL Material
Modifications~\cite{crestaldata2026}, a resource for learning and evaluating
materials-editing decisions. Version 1.0.0 contains $2{,}614{,}404$ computed
edit evaluations: $1{,}308{,}027$ for band gap and $1{,}306{,}377$ for
formation energy. These records represent $7{,}676$ Materials Project IDs
from the original $8{,}000$-material SFT source pool. The historical
$13{,}085$ demonstrations represent $7{,}394$ parents. Pool size, candidate
coverage, and demonstration coverage therefore describe different stages.

\paragraph{What is released.}
Each candidate links a starting material to an operation, its element
arguments, a resulting formula, and a predicted property. Starting CIFs
and structures are provided once per material ID. Edited atomic coordinates
are not included. The resource supports selecting target-directed
examples, constructing preferences among edits of one material, and
modeling action/property outcomes. The full candidate pool contains
alternatives of varying quality; selecting demonstrations for a desired
target remains a separate decision.

\begin{table}[!htbp]
\centering\small
\begin{tabular}{@{}lr@{}}
\toprule
Release view & Records \\
\midrule
Starting materials & 7,676 \\
Original candidate edits & 2,614,404 \\
Annotated candidate edits & 2,614,404 \\
Curated candidate edits & 2,289,095 \\
Historical SFT records & 13,085 \\
Release SFT conversations & 12,763 \\
\bottomrule
\end{tabular}
\caption{Version 1.0.0 release views. Views overlap and must not be summed.
The curated views were prepared for release and were not used in the
reported training experiments.}
\label{tab:release-views}
\end{table}

\paragraph{Raw and curated views.}
Original values are preserved separately from corrections. The legacy
source index is reused across materials, so the release exposes the
embedded Materials Project ID as the canonical parent key. In raw
formation-energy records the starting numeric field contains the source
band gap; the annotated view recovers the task-appropriate starting value
from the parent metadata. This changes $1{,}305{,}521$ values by more than
$10^{-6}$. The original field remains available for traceability.

The curated edit view excludes $303{,}268$ negative band-gap predictions
and removes $22{,}041$ duplicate records after that numeric filter.
Deduplication uses parent ID, task, starting formula and corrected value,
edit, resulting formula, and predicted resulting value. Repeated edits
with different outcomes remain available. The resulting $2{,}289{,}095$
records pass these numeric and schema checks; this is not independent
physical validation. Property outcomes are learned-model predictions,
not new DFT or experimental measurements.

The historical SFT view preserves all demonstrated records. A separate
release-template conversation view excludes four empty final rationales
and $318$ negative-gap examples, yielding $12{,}763$ conversations. Its
messages use task-correct starting values. These changes do not revise
which examples or prompts the historical models were trained on.

\paragraph{Splits and reproducibility.}
All views use the same deterministic $80/10/10$ material-ID hash assignment,
keeping one parent's edits and conversations in a single split. The material
counts are $6{,}139$ training, $807$ validation, and $730$ test IDs. These
are release splits, distinct from the original row-wise demonstration
split and the main study's $1{,}000$-material evaluation. All candidate
parents belong to the SFT source pool; none share an ID with the RL or
policy-evaluation pools. ID separation does not assert composition or
structure-equivalence separation.

The public, ungated release is version-pinned at
\url{https://huggingface.co/datasets/Amandee/CreSTAL-Material-Modifications/tree/v1.0.0}.
Data are offered under CC BY 4.0 and preparation scripts under MIT, with
source and teacher attributions. Parquet tables, cleaning and formatting
scripts, archive hashes, and a file checksum manifest accompany the data.
The supplied archives and the public CreSTAL repository document its
provenance; the exact original Materials Project snapshot was not recorded.

\section{Experimental Results}
\label{sec:supp-results}

\paragraph{Executed edits and target hits.}
These measures answer different questions. Execution rate is the fraction
of attempted edits recorded as executed. Target-hit rate is the fraction
of starting materials whose final recorded gap is within the target band.
Table~\ref{tab:supp-action} gives both denominators.

The execution counts come from the log fields
\path{successful_modifications} and \path{total_steps}; they are not an
independent check of every execution. Target hits count final recorded gaps in the
target band, including unchanged materials that started there. Thus, the
pre-SFT checkpoints' 12 hits with zero executed edits are not newly achieved hits.

\begin{table*}[t]
\centering\small
\begin{tabular}{lrrrr}
\toprule
Model & Stage & Hits & Executed/attempted & Execution rate \\
\midrule
Qwen3-4B & SFT & 111/1000 & 4229/6600 & 64.1\% \\
         & RL-1000 & 148/1000 & 3558/6432 & 55.3\% \\
Minitron-4B & SFT & 121/1000 & 4346/6607 & 65.8\% \\
         & RL-1000 & 135/1000 & 3923/6551 & 59.9\% \\
Llama-3.2-3B & SFT & 121/1000 & 4023/6579 & 61.2\% \\
         & RL-1000 & 119/1000 & 3230/6600 & 48.9\% \\
Phi-4-mini & SFT & 118/1000 & 3985/6662 & 59.8\% \\
         & RL-1000 & 104/1000 & 4988/6674 & 74.7\% \\
\midrule
CDVAE & Latent optimization & 143/1000 & --- & --- \\
\bottomrule
\end{tabular}
\caption{Held-out evaluation counts reconstructed from episode logs. Action
rates use attempted steps as the denominator; hits use starting materials.
CDVAE uses the same 1,000 starting materials and ten decoded
snapshots per start; its execution-rate fields are not LLM edit counters.}
\label{tab:supp-action}
\end{table*}

\paragraph{Paired evaluation.}
We use McNemar's test because SFT and RL hit/miss outcomes are paired by
material, and Holm correction to account for the four model comparisons.
For Qwen, both checkpoints hit on 20 materials and both miss on 761;
RL gains hits on 128 materials and loses hits on 91. The net gain is
37/1,000, or 3.7 percentage points. McNemar's test evaluates the imbalance
between gains and losses: under the null hypothesis, the two directions are
equally likely among pairs whose outcomes differ.

Exact two-sided tests give Qwen $p=0.0148$, Minitron $p=0.376$, Llama
$p=0.943$, and Phi $p=0.341$. Testing four models creates multiple
opportunities for a false positive; Holm adjustment controls the probability
of any false rejection across this family of tests. It gives adjusted
$p=0.059$ for Qwen and $p=1.000$ for the other models. Thus, Qwen's
observed gain meets the $0.05$ significance threshold before correction but
not after correction. This does not establish equal performance, and the
adjustment does not change the observed effect size. These tests concern material-level outcomes for the evaluated checkpoints.

\paragraph{Reward follow-ups.}
Two Qwen follow-ups evaluated on the same 1,000 materials and target produced
156/1000 hits for Progress--Success and 157/1000 for Tiered Target, compared
with 148/1000 for the original reward. Their execution rates were
62.7\% ($4060/6479$) and 60.9\% ($3927/6443$), respectively, using the
same logged execution counter.

\begin{table*}[t]
\centering\small
\begin{tabular}{lrrr}
\toprule
Reward & Hits & $\leq0.10$~eV & Median $d_f$ \\
\midrule
Original & 148/1000 & 176/1000 & 0.634 \\
Progress--Success & 156/1000 & 190/1000 & 0.562 \\
Tiered Target & 157/1000 & 188/1000 & 0.588 \\
\bottomrule
\end{tabular}
\caption{Qwen reward follow-ups. The second outcome counts materials within $0.10$~eV of the target;
the last gives the median final distance in eV. The primary measure remains
the $\pm0.05$~eV target-hit count.}
\label{tab:supp-rewards}
\end{table*}

\paragraph{Offline reward rescoring.}
On the same $16{,}000$ original-Qwen training outcomes, Pearson correlation
between the logged reward and the target-hit indicator is $r=0.215$.
Replacing the executed-edit score $1+u$ with $1+2u$, while retaining failure
penalties, gives $r=0.257$; this doubles the utility contribution and is
not the original training reward. Normalized progress plus a hit bonus
gives $r=0.596$. These comparisons hold proposals and outcomes fixed,
measuring how closely a scoring rule tracks target hits. The follow-up
hit counts in Table~\ref{tab:supp-rewards} instead evaluate policies
trained with the different rewards.

\subsection{Generative baselines and evaluation units}
\label{sec:generative-baselines}

\paragraph{CDVAE: optimization from a starting crystal.}
CDVAE~\cite{xie2021cdvae} supplies a latent-space alternative to explicit
language-model edits. Each evaluation crystal initializes one optimization
trajectory toward a band gap of $1.4$~eV. Ten saved latent states from that
trajectory are decoded into candidate crystals. They are snapshots along
one optimization, rather than ten independent optimization restarts.
The data-preparation procedure draws its training pool from the CreSTAL
RL materials and removes the evaluation IDs from its validation pool.

Decoded candidates are relaxed and scored with the materials tools. A
starting material is a hit if at least one decoded candidate has a
post-relaxation predicted gap within $0.05$~eV of $1.4$~eV, without an
additional geometry filter. The evaluation uses the same $1{,}000$ starting
material IDs as the LLM study. CDVAE reaches $143/1{,}000$ materials
($14.3\%$), with ten decoded candidates per start compared with at most
seven sequential LLM edit attempts (Table~\ref{tab:supp-action}).

\begin{figure}[!htbp]
\centering
\includegraphics[width=\linewidth]{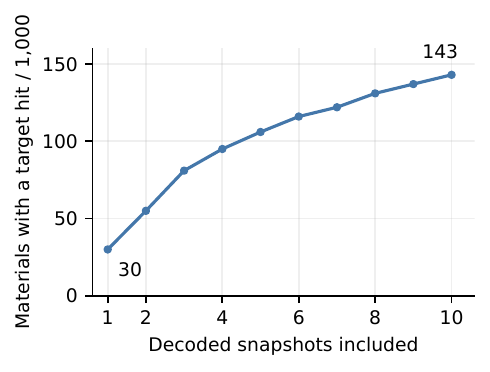}
\caption{CDVAE target coverage as saved decoded snapshots are included.
A hit requires at least one included candidate with a post-relaxation gap
within $0.05$~eV of $1.4$~eV, with no additional geometry filter. Counts use
all 1,000 starting materials as the denominator. Snapshot indices identify
stored candidates along a latent optimization, not LLM editing attempts.}
\label{fig:cdvae-snapshots}
\end{figure}

Figure~\ref{fig:cdvae-snapshots} shows how the any-snapshot result accumulates.
The first saved snapshot yields hits for $30$ materials; including all ten
raises the count to $143$. Each point includes all earlier snapshots in
stored order and counts a starting material only once. This makes explicit
how multiple decoded candidates contribute to the reported per-material
result.

\paragraph{DiffCSP: screening generated candidates.}
The DiffCSP~\cite{jiao2023diffcsp} evaluation contains $15{,}000$ generated
candidates without a mapping to the $1{,}000$ starting crystals. Relaxation
and band-gap prediction identify $170$ candidates within the same target
band, a generation yield of $1.13\%$, without an additional geometry
filter. Its denominator is generated candidates, whereas the CDVAE and LLM
results count successful starting materials.

\section{Earlier Greedy and Operation-Balanced SFT Experiments}
\label{sec:historical-sft}

These experiments examine whether selecting demonstrations with a more
even mix of operations changes the edits proposed after SFT. Greedy
selection chooses the plausible edit closest to the target across
operations. Operation-balanced selection assigns an operation before
choosing its best candidate, as described in Section~\ref{sec:synthetic-sft}.

The balanced runs evaluate the checkpoint after two SFT epochs. The greedy
runs use the checkpoint with the highest reported target-hit rate among
epochs one, two, and three. The evaluated material totals also vary by run
(Table~\ref{tab:historical-sft}). These historical summaries are presented
separately from the main study: they neither establish a common material
manifest across runs nor use the main study's equally weighted
$1{,}000$-material sample. Their rates describe the recorded runs rather
than a matched estimate of the effect of balancing.

\begin{table*}[t]
\centering\small
\begin{tabular}{@{}llrrrrr@{}}
\toprule
Model & SFT selection & Materials & \shortstack{Reported\\hits} & Hit rate & \shortstack{Cumulative\\hits at 7} & \shortstack{Parsed\\proposals} \\
\midrule
Llama-3.2-3B & Greedy & 8,592 & 149 & 1.73\% & 149 & 10,585 \\
 & Balanced & 8,680 & 320 & 3.69\% & 320 & 16,949 \\
Minitron-4B & Greedy & 6,212 & 376 & 6.05\% & 385 & 13,689 \\
 & Balanced & 8,680 & 534 & 6.15\% & 534 & 25,472 \\
Phi-4-mini & Greedy & 8,508 & 268 & 3.15\% & 271 & 12,248 \\
 & Balanced & 8,552 & 521 & 6.09\% & 525 & 35,408 \\
Qwen3-4B & Greedy & 6,100 & 552 & 9.05\% & 564 & 18,778 \\
 & Balanced & 8,680 & 821 & 9.46\% & 821 & 35,067 \\
\bottomrule
\end{tabular}
\caption{Historical SFT summaries. Balanced uses epoch 2; greedy selects
among epochs 1--3 by reported hit rate. ``Reported hits'' reproduces the
source's \texttt{target\_achieved\_count}; ``cumulative hits at 7'' reproduces
\texttt{success\_at\_7\_count}. The two counters differ in four rows and are
kept separate. Hit rate is reported hits divided by the actual material
total. These rows are not directly comparable to the main study's rates.}
\label{tab:historical-sft}
\end{table*}

\begin{figure*}[t]
\centering
\includegraphics[width=\textwidth]{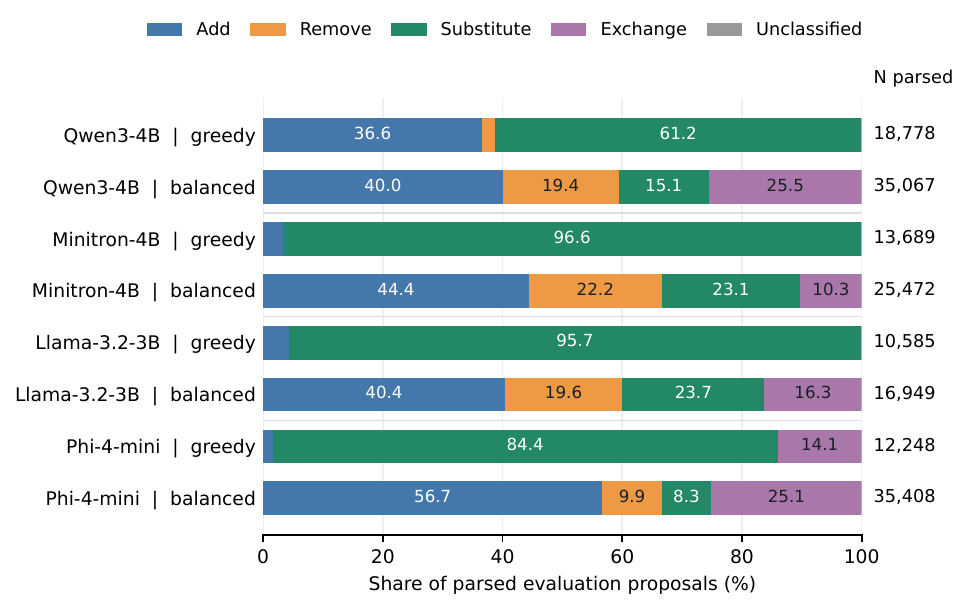}
\caption{Operation shares among parsed proposals in earlier SFT evaluations.
Each row is normalized by that run's parsed-proposal count, shown at right.
Seven greedy-Minitron parses have no assigned operation in the summary and
are retained as unclassified. Material totals and checkpoint-selection
rules differ as specified in Table~\ref{tab:historical-sft}; the plot
describes edit choices rather than a controlled targeting comparison.}
\label{fig:historical-operations}
\end{figure*}

Figure~\ref{fig:historical-operations} shows the operation distribution
among parsed evaluation proposals, including edits that subsequently fail
execution. Greedy SFT is associated with a strong preference for
substitution, especially for Llama and Minitron. The balanced runs propose
a broader mix of operations; balancing the demonstration-selection rule
does not force a uniform output distribution. These counts describe the
models' evaluation behavior, not the operation frequencies in their SFT
training data.

Two success summaries are retained: the reported target-achievement count
and the cumulative count through seven attempts. They coincide in four
runs and differ in four, so Table~\ref{tab:historical-sft} keeps both
columns. The operation-mix comparison follows from parsed proposal counts
and does not depend on which success counter is used.

\section{Target Hits by Starting Material and Attempt}
\label{sec:diagnostic-figures}

These plots examine which starting-gap groups reach the target and when
hits occur during an episode. Each SFT and RL-1000 evaluation uses the same
1,000 held-out materials; Qwen RL-200 has 944 completed episodes. Counts
were reconstructed from attempt histories and checked against episode summaries.

\begin{figure*}[t]
\begin{minipage}[t]{0.48\textwidth}
  \centering
  \includegraphics[width=\linewidth]{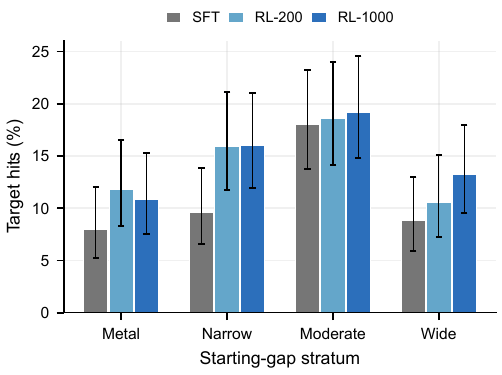}
  \caption{Qwen target hits by starting-gap group, with Wilson 95\% confidence
  intervals. SFT and RL-1000 each have 250 materials per group; RL-200
  has 237, 233, 237, and 237 (metal, narrow, moderate, wide).
  Each bar uses the number of completed materials in that group.}
  \label{fig:supp_qwen_strata}
\end{minipage}\hfill
\begin{minipage}[t]{0.48\textwidth}
  \centering
  \includegraphics[width=\linewidth]{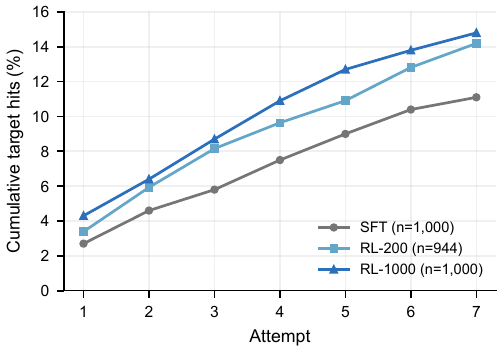}
  \caption{Qwen cumulative target hits over seven attempts. Final counts are
  111/1,000 (SFT), 134/944 (RL-200), and 148/1,000 (RL-1000).
  A hit is first recorded when an executed edit reaches the target band.}
  \label{fig:supp_qwen_success_k}
\end{minipage}
\end{figure*}

\begin{figure*}[t]
  \centering
  \includegraphics[width=\textwidth]{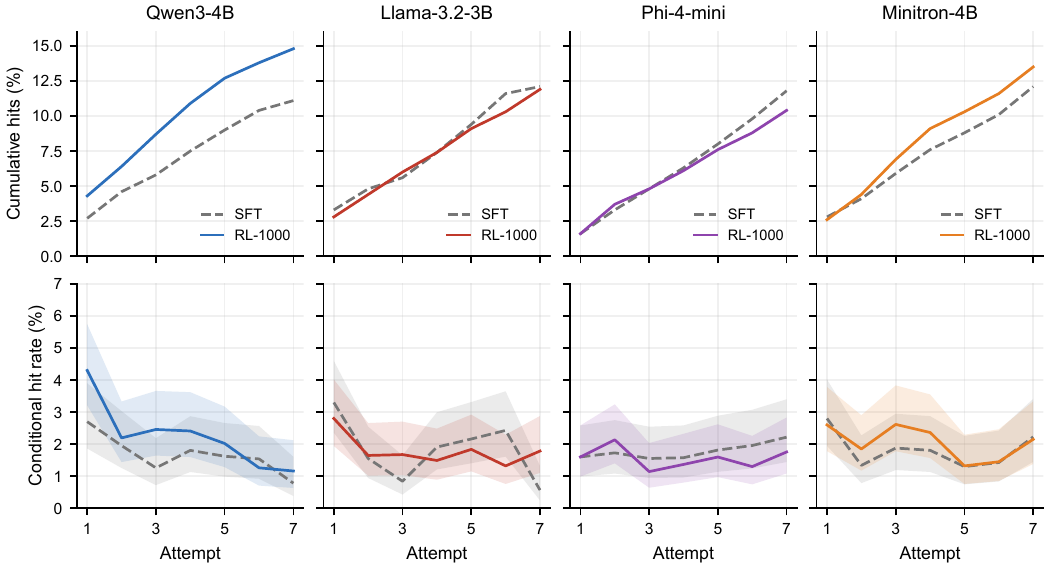}
  \caption{Cumulative target hits (top) and conditional hit rates (bottom)
  for SFT and RL-1000, with 1,000 materials per run. Conditional rates divide
  new hits at each attempt by materials without an earlier hit; shading shows
  Wilson 95\% confidence intervals.}
  \label{fig:supp_all_models_hazard}
\end{figure*}

\section{Distance from the Target}

The histograms show where final recorded gaps fall. The tolerance curves
show how many materials count as hits as the allowed distance from
$1.4$~eV increases. Together they distinguish changes near the target from
changes farther away.

All plots use the same 1,000 materials per SFT/RL-1000 evaluation. Histograms
count those materials equally. Tolerance curves weight the starting-gap
groups by their proportions in the held-out pool, so their percentages need
not equal the main text's hit counts divided by 1,000.

\begin{figure*}[t]
  \centering
  \includegraphics[width=\textwidth]{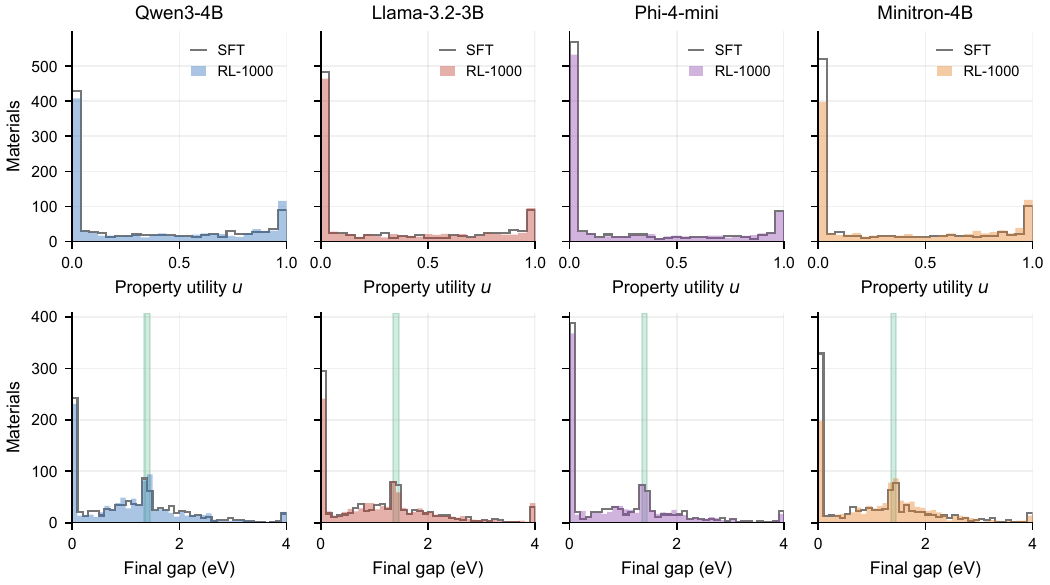}
  \caption{Band-gap reward term $u$ (top, labeled property utility) and final
  predicted gaps (bottom), with each material counted equally. Here $u$ is
  recomputed from the dataset starting gap and final value using
  Eq.~\eqref{eq:supp-utility}. It excludes check bonuses and structural
  reductions, so it is not the training reward for an individual edit.
  Histograms use 25 bins for $u$ over $[0,1]$ and 40 gap
  bins over $[0,4]$~eV, clipping gaps to that range for display only.
  Green marks the $1.4\pm0.05$~eV target band.}
  \label{fig:supp_distributions}
\end{figure*}

\begin{figure*}[t]
  \centering
  \includegraphics[width=\textwidth]{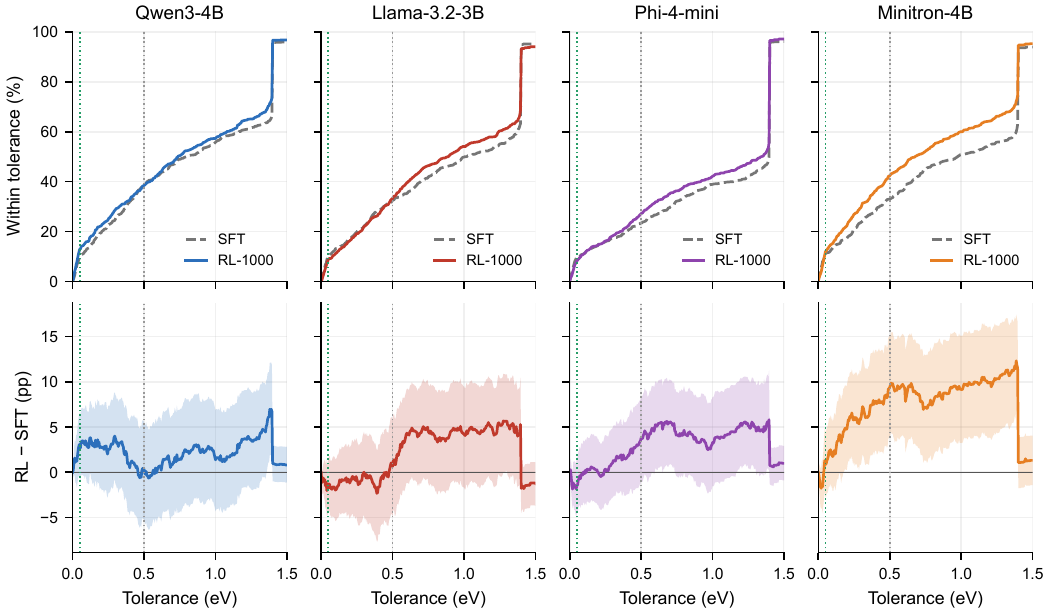}
  \caption{Fraction within tolerance of $1.4$~eV (top) and RL-1000 minus
  SFT in percentage points (bottom), weighted by the starting-gap groups' proportions in the held-out pool.
  SFT and RL are paired on the same 1,000 materials for each model. The grid runs from
  0 to $1.5$~eV in $0.005$~eV increments, including exactly $0.05$~eV
  (green); gray marks the $0.5$~eV scale in the band-gap reward term.
  Shading shows 95\% intervals from 2,000 bootstrap resamples (seed 0),
  preserving SFT/RL pairs and starting-gap groups. Intervals apply at each
  tolerance separately, not simultaneously across the whole curve.}
  \label{fig:supp_tolerance}
\end{figure*}


\section{Changes in Model Outputs and Edit Choices}
\label{sec:supp-training-behavior}

The training curves show how the model's outputs change during RL.
KL divergence measures departure from the reference model's output
probabilities. Entropy measures how spread out the choices are. The
training log's action entropy concerns full parsed edit tuples (operation
and selected elements), while the later evaluation plot measures entropy
over the four operation types alone.
The later figures examine proposed edits during held-out evaluation.

\begin{figure*}[t]
    \centering
    \includegraphics[width=\textwidth,height=0.22\textheight,keepaspectratio]{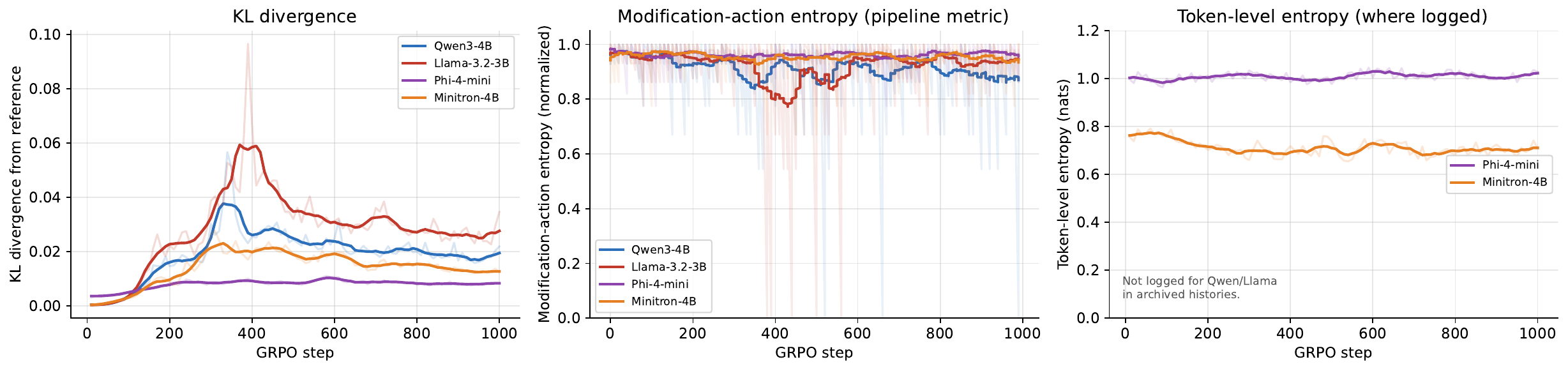}
    \caption{Logged KL divergence, normalized action entropy, and token
    entropy for the four RL runs. Faint curves show raw values; solid curves
    use centered moving averages over 7, 25, and 7 logged points, respectively.
Action entropy is computed over parsed edit tuples and normalized by the
logarithm of the number of distinct observed tuples.
    Token entropy was logged only for Phi and Minitron.}
    \label{fig:supp-kl-entropy}
\end{figure*}

KL and available token entropy each have 100 recorded points at training
steps 10--1,000; action-tuple entropy has 500 at steps 0--990. Smoothing averages
neighboring recorded points without filling missing values. The corresponding
log fields are \path{train/kl}, \path{train/entropy}, and
\path{policy/action_entropy_norm}.

The element plot compares which elements the models propose to introduce
at the final RL checkpoint. It is a comparison between models, not a record
of how element preferences change during training.

\begin{figure*}[t]
    \centering
    \includegraphics[width=0.92\textwidth,height=0.22\textheight,keepaspectratio]{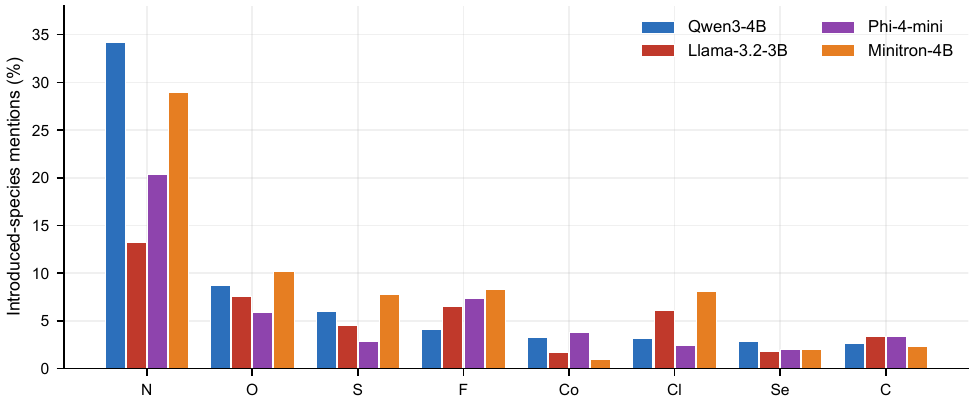}
    \caption{Elements selected in parsed RL-1000 edit proposals. Each
    \texttt{add} or \texttt{substitute} proposal contributes one mention of
    its introduced element, regardless of execution success or atoms affected.
    Percentages use all such mentions for that model; the eight most frequent
    Qwen elements are displayed for all models. }
    \label{fig:supp-introduced-elements}
\end{figure*}

The next figure shows how often Qwen proposes each of the four edit types
at different checkpoints. SFT and RL-1000 use 1,000 completed episodes each;
RL-200 uses 944. Both edit-choice plots count proposals that could be parsed
into edits, including those that later failed execution.

\begin{figure*}[t]
    \centering
    \includegraphics[width=0.92\textwidth,height=0.22\textheight,keepaspectratio]{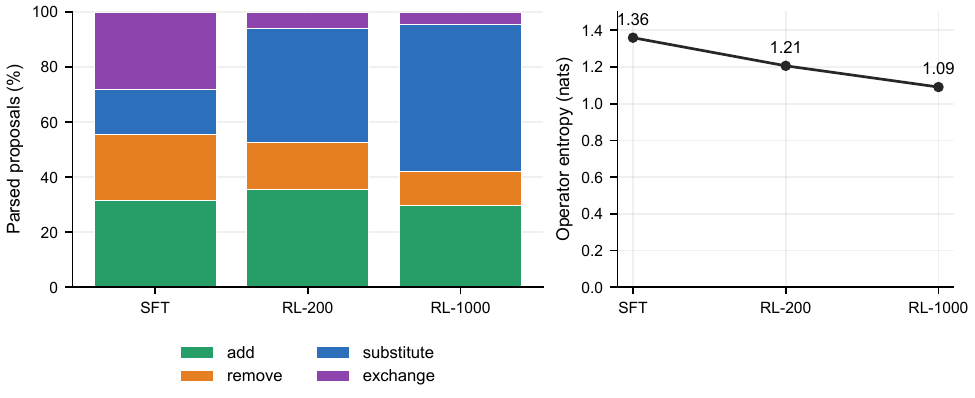}
    \caption{Qwen's choice of edit type (left) and the spread across those four
    choices, measured by Shannon entropy in nats (right). Both panels use the
    same counts of parsed proposals, including those that failed execution.}
    \label{fig:supp-action-specialization}
\end{figure*}

\onecolumn
\twocolumn
\section{Interpretation and Implementation Scope}
\label{sec:implementation-scope}

\paragraph{Predicted outcomes and physical validation.}
Target hits refer to the recorded band gap, with post-edit gaps supplied
by the learned property predictor. Relaxing a structure adjusts its atomic
positions under the learned force model; it does not independently
establish its experimental band gap, synthesizability, or thermodynamic
stability. The force and band-gap predictors are separate MatDeepLearn
models. The retained relaxation uses fixed-cell FIRE, a force threshold
of $0.001$~eV/\AA, and at most $500$ steps. A returned structure can still
be scored when the iteration limit is reached.

\paragraph{Recorded structural checks.}
The reward implementation can reduce an outcome score when diagnostics
report a steric clash or excessive volume expansion. Missing diagnostics,
however, can be represented by zero distances, zero volume changes, and
false clash flags. In the original Qwen training records, all $15{,}678$
executed proposals have those default-valued geometry fields. These fields
alone therefore do not demonstrate that each geometric quantity was
measured. Target-hit reporting uses the gap criterion without an additional
geometry filter for both editing and generative methods.

\paragraph{Formula shown to the policy and structure passed to tools.}
The environment maintains a displayed formula separately from the atomic
structure. Addition inserts one atom into the unit cell, while formula
updates can operate on a reduced formula. When the cell contains multiple
reduced formula units, the displayed formula after addition can therefore
differ from the composition of the structure sent to the predictor. For
example, adding one N atom to a cell with composition
$\mathrm{V}_{6}\mathrm{O}_{10}\mathrm{F}_{2}$ produces
$\mathrm{V}_{6}\mathrm{O}_{10}\mathrm{F}_{2}\mathrm{N}$, while the displayed
update from $\mathrm{V}_{3}\mathrm{O}_{5}\mathrm{F}$ can be
$\mathrm{V}_{3}\mathrm{N}\mathrm{O}_{5}\mathrm{F}$.
Property predictions correspond to the edited structure; this mismatch
affects the composition presented to the policy on a later attempt.

\paragraph{Runtime failures labeled as geometry.}
The $-2$ penalty in the reported training logs is an execution-failure
penalty. The observed exceptions reference an unassigned optimizer-step
variable; the retained single-atom relaxation branch can return that
variable without assigning it. These events are logged under a geometry
category, but describe a runtime exception rather than a measured clash
or volume expansion. The original runs contain $45$ such Qwen events,
$59$ Llama events, $61$ Phi events, and $39$ Minitron events.
The separate branch for reported physical defects removes the domain bonus
and clamps positive property utility; it should be distinguished from
these execution exceptions.

\paragraph{Separation of materials and demonstrations.}
The SFT-source, RL-source, and evaluation pools are disjoint by Materials
Project ID. This is an ID-based split: it does not assert separation by
composition or structural equivalence. There are $109$ distinct evaluation
formula strings shared with the SFT pool and $214$ shared with the RL pool.
Within the SFT demonstration dataset, splitting by row also permits
demonstrations from the same parent material to occur in different
internal splits. These internal splits should be distinguished from the
held-out policy evaluation.

\paragraph{What the learned text establishes.}
The generated hypotheses provide accompanying reasoning for selected edits.
They are not verified causal explanations. Likewise, changes in target
hits and edit choices characterize the evaluated policies; they do not by
themselves establish that a policy learned to plan over complete episodes.

\paragraph{Reward choices, evaluation tolerance, and training variability.}
The check-bonus coefficients were selected empirically during reward-design
experiments. The available record does not support reconstructing a
controlled coefficient sweep or attributing performance to an optimal
choice. The two evaluated reward variants change the scoring rules and,
for Tiered Target, the check bonuses as well.

The $\pm0.05$~eV target band is an arbitrary, deliberately strict evaluation
choice, not an estimate of predictor accuracy or a physically calibrated
acceptance threshold. Reported hit rates depend on this choice; the
existing distance and tolerance plots show outcomes beyond the single
cutoff. Only one training seed was used per reported setting. Material-level
paired tests and bootstrap intervals characterize evaluation outcomes,
not variation across independently trained models. Repeated training and
independent property validation remain necessary to characterize robustness.

\end{document}